\documentclass{article}

\usepackage{microtype,graphicx,subcaption,booktabs}
\usepackage[T1]{fontenc}
\usepackage[utf8]{inputenc}
\usepackage{xurl}
\usepackage{hyperref}

\usepackage[preprint]{icml2027}
\hypersetup{pdfsubject={Preprint}}

\usepackage{amsmath,amssymb,mathtools,amsthm}
\usepackage[capitalize,noabbrev]{cleveref}
\newtheorem{theorem}{Theorem}[section]

\theoremstyle{definition}

\newtheorem{assumption}[theorem]{Assumption}
\newcommand{\VenueTable}[3]{%
  \centering
  \caption{#1}\label{#2}
  #3\par
}

\newcommand{\PaperTitle}{CD-Spec: Lossless Cross-Block Self-Speculative Decoding for Continuous Diffusion Language Models}
\icmltitlerunning{CD-Spec: Lossless Cross-Block Self-Speculative Decoding for Continuous Diffusion Language Models}

\begin{document}

\twocolumn[
  \icmltitle{\PaperTitle}
  \begin{icmlauthorlist}
    \icmlauthor{Keyi Li}{pku}
    \icmlauthor{Ziao Xiao}{pku}
    \icmlauthor{Yufei Ma}{pku}
  \end{icmlauthorlist}
  \icmlaffiliation{pku}{Peking University}
  \icmlcorrespondingauthor{Yufei Ma}{yufei.ma@pku.edu.cn}
  \icmlkeywords{Continuous diffusion language models, flow matching, speculative decoding, inference acceleration}
  \vskip 0.3in
]
\begin{NoHyper}\printAffiliationsAndNotice{}\end{NoHyper}

\begin{abstract}
{\emergencystretch=1.5em\looseness=-1 Continuous diffusion and flow language models (CDLMs) achieve strong reasoning, coding, and instruction-following performance through iterative bidirectional refinement. However, in blockwise generation, waiting for each block to finish all $T$ refinement steps before starting the next limits decoding speed, while shortcuts that skip steps or alter the sampler can compromise generation quality. We find that a block's interim predicted token sequence often matches its final output well before step $T$, even as its continuous state continues to evolve. We propose a training-free, \emph{algorithmically lossless} cross-block self-speculative trajectory pipeline, CD-Spec, that uses these interim predictions as provisional prefixes to advance the active block and a cascade of future blocks together in one packed forward pass. For models where earlier blocks influence later ones solely through committed discrete tokens, confirming provisional prefixes lets downstream blocks directly retain their completed steps along native serial trajectories. When interim predictions shift, mid-flight hot-swap redirects downstream blocks to the updated prefix, while a bounded Vault caches detached trajectories and restores them if an earlier prefix recurs. To avoid wide-block compute saturation, a marginal-cost gate limits speculative depth using profiled GPU step latency. Across six configurations of four models from three families (Lafa, LLaCO, and Sigma) and four benchmarks, our pipeline achieves $1.50\times$--$4.94\times$ average decoding speedup without altering the native sampling rule.\par}

\end{abstract}
\section{Introduction}
\label{sec:intro}
\begin{figure*}[!t]
  \centering
  \includegraphics[width=\textwidth, trim=11.2 9.0 11.2 2.8, clip]{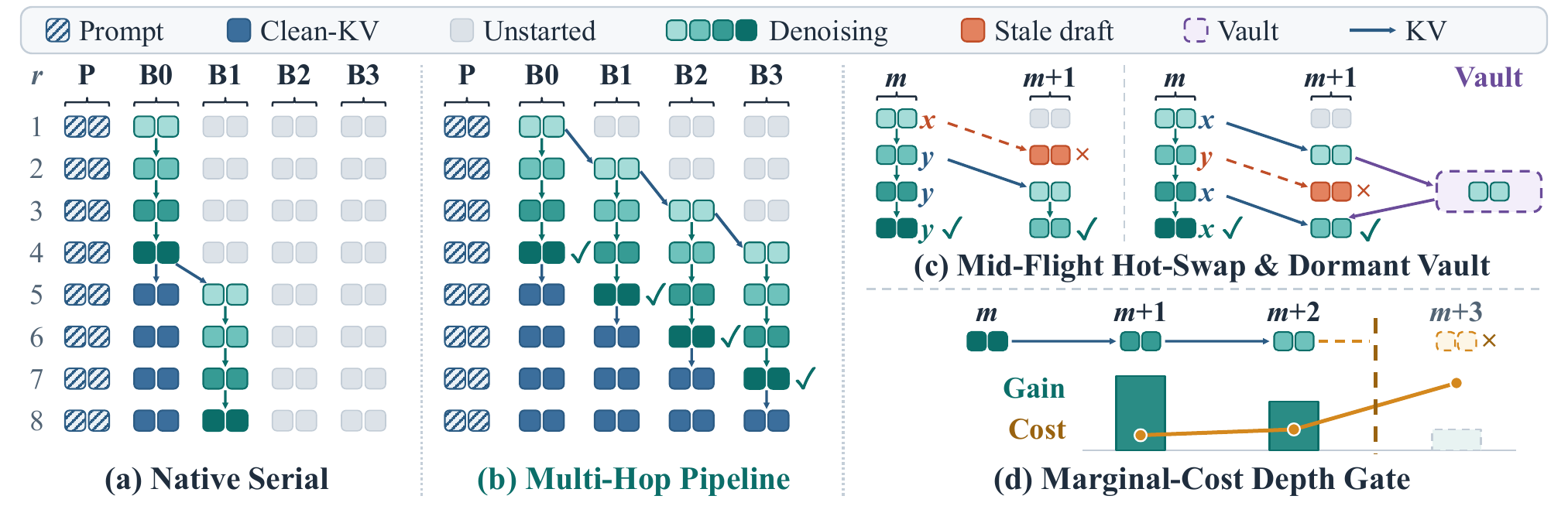}
  \caption{Cross-block self-speculative trajectory pipelining on an illustrative example. (a)~Native serial decoding finishes each block before starting the next. (b)~Cascaded clean-KV handoffs advance active and future blocks in one packed pass (\Cref{sec:method-pipeline}). (c)~Mid-flight hot-swap redirects stale drafts on monotone revisions (left), and the Vault restores detached trajectories on revisits (right). (d)~Auto-Roofline truncates lookahead once marginal pass cost exceeds expected step gain (\Cref{sec:method-stabilizers}).}
  \label{fig:overview}
\end{figure*}

Diffusion and flow-matching language models offer an alternative to autoregressive (AR) models by replacing left-to-right token commitment with bidirectional context modeling and parallel multi-token refinement~\citep{NEURIPS2025_48b383b2, ye2025dream7bdiffusionlarge, ICLR2025_7ede97c3}. While early scaling efforts focused mainly on discrete masked diffusion over categorical vocabularies, recent work has scaled \emph{continuous} diffusion and flow language models (CDLMs; \citealp{tang2026survey}) to 7B--8B parameters, including Sigma~\citep{yang2026largelanguagecontinuousdiffusion}, Lafa~\citep{chavan2026largeflowlanguagemodels}, and LLaCO~\citep{jia2026llacocontinuousdiffusionlarge}.

Unlike discrete diffusion models that transition through \texttt{[MASK]} tokens~\citep{NEURIPS2025_48b383b2, ye2025dream7bdiffusionlarge}, CDLMs evolve token representations jointly along smooth ODE, stochastic-denoising, or spherical-geodesic trajectories in continuous embedding space~\citep{NEURIPS2023_35b5c175, chavan2026largeflowlanguagemodels, yang2026largelanguagecontinuousdiffusion, jia2026llacocontinuousdiffusionlarge, tang2026survey}. Evolving representations in continuous space avoids the independent-token factorization error of few-step discrete parallel unmasking~\citep{tang2026survey}, enables fine-grained semantic revision without premature hard token commitments~\citep{jia2026llacocontinuousdiffusionlarge}, and supports smooth embedding-space guidance~\citep{yang2026largelanguagecontinuousdiffusion, chavan2026largeflowlanguagemodels}. A prominent block-causal design in large-scale CDLMs~\citep{ICLR2025_7ede97c3, han-etal-2024-david, tang2026survey} pairs $T$-step intra-block bidirectional refinement with causal KV caching over committed discrete prefix tokens, matching or surpassing comparably sized AR and discrete diffusion models on reasoning, coding, and instruction following~\citep{yang2026largelanguagecontinuousdiffusion, chavan2026largeflowlanguagemodels, jia2026llacocontinuousdiffusionlarge}.

Despite parallel refinement within each block, block-causal CDLMs face a strict sequential bottleneck \emph{across} blocks. Block $m{+}1$ cannot start until block $m$ finishes all $T$ continuous steps and commits its prefix KV. In single-request decoding, each forward pass therefore streams multi-gigabyte weights for only $B$ active tokens, leaving the GPU memory-bandwidth bound (e.g., $4.9\,\mathrm{tok/s}$ on $32$-step Lafa-8B). Existing training-free shortcuts reduce step counts only by altering the native sampling trajectory and are thus not algorithmically lossless: without trajectory equivalence, cross-block state promotion or step batching~\citep{shen2026blockaheadpromotingsampler, NEURIPS2025_f588cca6} risks degrading generation quality, whereas conservative early stopping~\citep{vaina2024diffusionlanguagemodelsgeneration, zuo2026adaelfadaptivesamplingefficient} yields only modest speedups.

Speculative decoding methods for AR and discrete diffusion models~\citep{pmlr-v202-leviathan23a, chen2023acceleratinglargelanguagemodel, wu2026free, pmlr-v306-pan26e} do not directly apply either. AR speculative decoding~\citep{pmlr-v202-leviathan23a, chen2023acceleratinglargelanguagemodel} uses token-level causal masking to verify an entire draft continuation in one forward pass, whereas determining a CDLM block's exact output requires running its full $T$-step nonlinear trajectory from its initial noise seed. Discrete-diffusion speculative decoding~\citep{wu2026free, pmlr-v306-pan26e} relies on a \texttt{[MASK]}-unmasking order to freeze subsets of tokens early. In a CDLM block, all $B$ continuous vectors co-evolve synchronously across all $T$ steps without \texttt{[MASK]} states or partial token freezing.

\textbf{Motivating observations.} Profiling native block-causal CDLM trajectories across all four benchmarks ($256$ prompts per configuration) shows that discrete token readouts stabilize well before the $T$-step trajectory finishes (Figure~2b). Although continuous vectors keep moving until commitment, a block's interim argmax token sequence already matches its terminal output $y_m$ after just one evaluation on $60\%$--$63\%$ of narrow blocks ($B{=}4$), and reaches $47\%$--$52\%$ near mid-trajectory on wide blocks ($B{=}32$ Sigma-8B). At the Sigma-8B midpoint, empirical whole-block agreement is $6.2\times$ to $73\times$ higher than the product of marginal per-position token agreement rates would predict under independent errors (Figure~2a). Early agreement, however, is not always permanent (Figure~3a): $29.0\%$--$36.9\%$ of $B{=}4$ blocks and $49.5\%$--$74.2\%$ of $B{=}32$ blocks revise their step-$1$ readout monotonically ($x{\to}y$), while $11.0\%$--$38.4\%$ of $B{=}32$ blocks revisit an earlier readout non-monotonically ($x{\to}y{\to}x$). On $16$-step Sigma-8B, roughly $15\%$--$17\%$ of blocks that already match $y_m$ near mid-trajectory temporarily change before returning to $y_m$ (Figure~3b).

Two properties of block-causal CDLMs allow us to turn this early agreement into algorithmically lossless acceleration. First, inter-block conditioning depends solely on the clean KV cache of committed discrete tokens rather than continuous representations. Starting block $m{+}1$ early from its native noise seed on the clean KV of an interim block guess therefore produces intermediate continuous states identical to serial decoding whenever terminal evaluation confirms that guess. Second, because single-block decoding processes only $B$ tokens per step in a memory-bandwidth-bound regime, co-batching several speculative future blocks alongside the active block adds little marginal latency per pass.

\textbf{Our approach.} The key idea of CD-Spec, our cross-block self-speculative trajectory pipeline (Figure~1), is to advance the active root block together with a cascade of speculative future blocks in a single block-causal forward pass, fusing provisional clean-KV writes and retaining all completed steps once upstream prefixes verify. Looking multiple blocks ahead is needed to surpass the $<2\times$ ceiling of one-hop overlap, but naive deep chaining wastes GPU compute when upstream guesses shift and can even run slower than serial decoding. To handle mid-flight revisions, \emph{mid-flight hot-swap} redirects downstream blocks immediately when an upstream readout changes, while a bounded \emph{dormant trajectory Vault} caches detached partial trajectories and restores them in place if an earlier readout recurs. Finally, \emph{Auto-Roofline marginal-cost gating} uses profiled multi-block step latency to cap lookahead depth before co-batching saturates GPU compute (Figure~1d).

Our main contributions are:
\begin{itemize}
  \item We characterize correlated early whole-block readout agreement and non-monotone reversals in block-causal CDLMs, and prove exact cross-block trajectory inheritance under discrete-prefix conditioning.
  \item We design a training-free, algorithmically lossless speculative pipeline combining packed provisional clean-KV writes, mid-flight hot-swap, a bounded trajectory Vault, and marginal-cost depth gating for narrow- and wide-block CDLMs.
  \item Across six CDLM configurations and four benchmarks, our pipeline achieves $1.50\times$--$4.94\times$ macro decode speedups, outperforming two tuned lossless two-stage baselines on all $24$ configuration--benchmark pairs.
\end{itemize}

\section{Related Work}
\label{sec:related}
\begin{figure*}[!t]
  \centering
  \includegraphics[width=\textwidth]{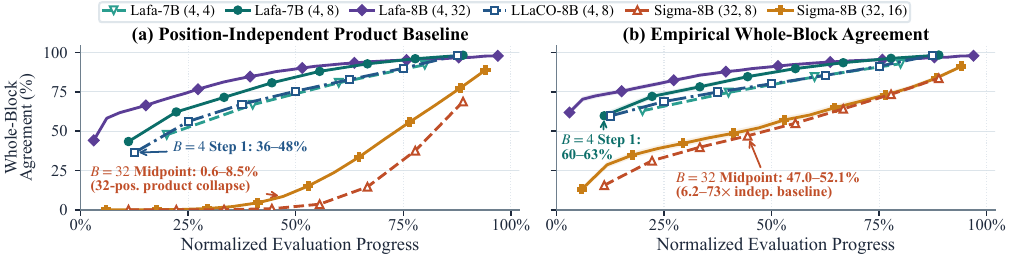}
  \caption{Whole-block readout agreement across six CDLM configurations ($256$ prompts each, $60{,}608$ blocks; shaded bands show prompt-clustered $95\%$ CIs), comparing the position-independent product baseline~(a) with empirical agreement~(b).}
  \label{fig:early-agree}
\end{figure*}

\textbf{Continuous diffusion and flow language models.}
Continuous language models generate text by iteratively mapping noise to continuous token representations~\citep{tang2026survey}. Full-sequence formulations denoise all tokens jointly in learned embedding, probability-simplex, or spherical spaces, including early small-scale models~\citep{NEURIPS2022_1be5bc25, dieleman2022continuousdiffusioncategoricaldata, NEURIPS2023_35b5c175, karimi-mahabadi-etal-2024-tess}, continuous flow and flow-map generators~\citep{lee2026flow, pmlr-v306-roos26a, hu2026elf, lee2026asynchronousflowmaplanguage}, and full-sequence adaptations of large pretrained backbones~\citep{tae-etal-2025-tess, yu-etal-2026-dsl}.
Other works diffuse in autoencoded latent spaces~\citep{NEURIPS2023_b2a2bd5d, NEURIPS2023_fdba5e0a, guo2026continuous, guo2026cola2coadaptivehierarchicallanguage, liang2026auroralmautoencodingunifiedrepresentation} or attach bitwise diffusion heads~\citep{zhuang2026bitlmunlockingmultitokenlanguage}.
To support exact prefix KV caching at scale on reasoning and coding tasks, recent CDLMs~\citep{yang2026largelanguagecontinuousdiffusion, chavan2026largeflowlanguagemodels, jia2026llacocontinuousdiffusionlarge} build on semi-autoregressive block designs~\citep{han-etal-2023-ssd, han-etal-2024-david, ICLR2025_7ede97c3}, refining $B$ continuous token states bidirectionally over $T$ steps per block and committing finalized discrete tokens into the causal prefix KV cache~\citep{tang2026survey}. We accelerate inference for these block-causal CDLMs without retraining or altering their native trajectories.

\textbf{Speculative decoding across language model families.}
In autoregressive LLMs, speculative decoding~\citep{pmlr-v202-leviathan23a, chen2023acceleratinglargelanguagemodel} and tree or self-speculative extensions~\citep{pmlr-v235-cai24b, pmlr-v235-li24bt, pmlr-v235-fu24a} verify draft token sequences in a single causal pass against the AR target distribution, while hybrid diffusion-drafter schemes~\citep{pmlr-v306-chen26bv, shen2026flashmapflowmapspeculative, aktas2026chainflowfewsteplatentflow} still rely on an AR verification head absent in pure CDLMs~\citep{jia2026llacocontinuousdiffusionlarge}.
Early-exit and looped AR speculation~\citep{hooper2024speedspeculativepipelinedexecution, cho2026loopspecpipelinedselfspeculativedecoding, liu2026loopaheadspeculatingaheadfaster, xiao2026loopskimlosslessmultidepthspeculative} drafts single causal tokens from intermediate layers or recurrent depths where subsequent tokens read layerwise KV states at matching depths, whereas block-causal CDLMs condition across blocks solely through finalized discrete-prefix KV.
In discrete masked diffusion~\citep{NEURIPS2025_48b383b2, ye2025dream7bdiffusionlarge, cheng-etal-2026-sdar}, where conservative decoding unmasks only one or a few \texttt{[MASK]} tokens per step, self-speculative methods~\citep{wu2026free, pmlr-v306-pan26e} collapse sequential unmasking steps into a single verification pass over drafted discrete token paths (within or across blocks).
Because a CDLM block updates all $B$ continuous vectors jointly across $T$ serially dependent steps without absorbing states, intra-block steps cannot be collapsed into one pass without altering the native trajectory, requiring lossless acceleration to overlap full $T$-step trajectories across blocks via verified clean-prefix KV.

\textbf{Trajectory shortcuts and parallel solvers for continuous diffusion.}
Few-step distillation via consistency, flow-map, or distribution-matching objectives~\citep{lee2026flow, pmlr-v306-roos26a, chavan2026largeflowlanguagemodels, yang2026largelanguagecontinuousdiffusion} and offline calibrated timestep placement~\citep{zheng2026steprightplaceunderstanding} improve generation under small step budgets; our inference-time pipeline is orthogonal to both and accelerates few-step CDLMs down to $4$ steps.
At runtime without retraining, existing acceleration methods fall into three categories that forfeit exact per-sample trajectories: (i)~\emph{early halting}~\citep{vaina2024diffusionlanguagemodelsgeneration, li2026elfrextendingcontinuousdiffusion, zuo2026adaelfadaptivesamplingefficient} truncates remaining steps once predictions stabilize, yielding only modest speedups when tuned conservatively; (ii)~\emph{intra-trajectory timestep parallelization} evaluates multiple steps of one trajectory concurrently via reuse-then-predict step batching~\citep{NEURIPS2025_f588cca6}, nonzero-tolerance Picard iteration on long schedules ($T \gg 50$;~\citealp{NEURIPS2023_0d1986a6}), or speculative sampling over stochastic transition densities that preserves the target trajectory distribution without guaranteeing pathwise identity under shared randomness~\citep{pmlr-v267-de-bortoli25a}; and (iii)~\emph{unverified cross-block state promotion}~\citep{shen2026blockaheadpromotingsampler} conditions the next block on uncommitted states without re-verification, risking quality degradation.
By contrast, we keep each block's native $T$-step trajectory intact and overlap blocks solely through verified discrete-prefix clean KV.

\section{Method}
\label{sec:method}

\subsection{Preliminaries and Algorithmically Lossless Trajectory Inheritance}
\label{sec:method-exactness}

Given a prompt $x_{\text{pre}}$, a block-causal CDLM generates response blocks $y_0, y_1, \dots$ of width $B$ over vocabulary $\mathcal{V}$. Conditioned on previously committed blocks $y_{<m} = (y_0, \dots, y_{m-1})$ with $y_k \in \mathcal{V}^B$, native serial decoding (Figure~1a) generates block $m$ under a nominal $T$-step schedule using $R$ sequential network evaluations (NFEs).
Specifically, $R{=}T{+}1$ on self-conditioned Lafa and Sigma (one non-self-conditioned plus $T$ self-conditioned evaluations, including Sigma's $t{=}0$ readout) and $R{=}T$ on non-self-conditioned LLaCO; we retain $(B, T)$ for each nominal configuration.

Let $S_m^{(u)}$ denote block $m$'s continuous intra-block state after evaluation $u \in \{0, \dots, R\}$ (for brevity, evaluation step $u$, so step~$1$ denotes $u{=}1$), packaging its $B$ evolving continuous representations and any self-conditioning state, with initial noise $\xi_{m,0}$ (fixing $S_m^{(0)}$) and stepwise re-noising $\xi_{m, u}$ ($\xi_m \equiv (\xi_{m,u})_{u=0}^R$) indexed deterministically by $(m, u)$ regardless of restarts. At each evaluation $u \in \{1, \dots, R\}$, the deterministic update $\Phi_\theta^{(u)}$ emits $S_m^{(u)}$ and tokenwise readout scores $L_m^{(u)} \in \mathbb{R}^{B \times |\mathcal{V}|}$, yielding an interim discrete readout $\hat{y}_m^{(u)} = (\hat{y}_{m,1}^{(u)}, \dots, \hat{y}_{m,B}^{(u)}) \in \mathcal{V}^B$ at no extra model call:
\begin{equation}
  \begin{aligned}
    \big(S_m^{(u)},\, L_m^{(u)}\big) &= \Phi_\theta^{(u)}\!\big(S_m^{(u-1)},\, C_m,\, \xi_{m, u}\big), \\
    \hat{y}_{m, i}^{(u)} &= \arg\max_{v \in \mathcal{V}} L_{m, i}^{(u)}(v) \quad (1 \le i \le B),
  \end{aligned}
  \label{eq:native-step}
\end{equation}
where $C_m$ is the inter-block prefix conditioning state and block $m$ commits $y_m = \hat{y}_m^{(R)}$ at terminal evaluation $R$.

\begin{figure}[!t]
  \centering
  \includegraphics[width=\columnwidth]{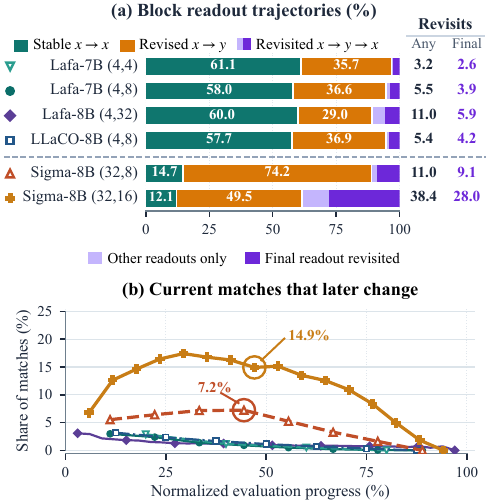}
  \caption{Block readout dynamics across $(B, T)$ configurations on the prompts of Figure~2. (a)~Trajectory shares across step-$1$ stable, monotone revised, and revisited regimes, with total (\emph{Any}) and final-readout (\emph{Final}) revisit rates. (b)~Percentage of current final-output matches that temporarily change at a later step.}
  \label{fig:regimes}
\end{figure}
\begin{assumption}[Discrete-Prefix Boundary Sufficiency]
\label{assump:discrete-boundary}
The inter-block conditioning state seen by block $m$ depends on preceding blocks solely through their committed discrete tokens:
\begin{equation}
  C_m = F_\theta(x_{\text{pre}}, y_{<m}).
  \label{eq:discrete-prefix-kv}
\end{equation}
\end{assumption}

\Cref{assump:discrete-boundary} holds natively in the block-causal samplers of~\citet{yang2026largelanguagecontinuousdiffusion, chavan2026largeflowlanguagemodels, jia2026llacocontinuousdiffusionlarge}, where $F_\theta(x_{\text{pre}}, y_{<m})$ is the causal \emph{clean-KV} cache over noise-free token embeddings of $(x_{\text{pre}}, y_{<m})$ (block slice $\mathrm{KV}(y_k)$), unlike latent-space models that pass continuous latents across blocks (e.g., Cola-2B;~\citealp{guo2026continuous}). Because empirical whole-block agreement $\Pr[\hat{y}_m^{(u)}{=}y_m]$ far exceeds the position-independent product $\prod_{i=1}^{B}\!\Pr[\hat{y}_{m,i}^{(u)}{=}y_{m,i}]$ early in progress $u/R < 1$ (Figure~2), downstream blocks can start their native trajectory before block $m$ finishes:

\begin{theorem}[Exactness of Cross-Block Trajectory Inheritance]
\label{thm:exact-inheritance}
Under \Cref{assump:discrete-boundary}, exact real arithmetic, identical global token positions, and shared block seed $\xi_{m+1}$, suppose block $m{+}1$ executes $u \in \{1, \dots, R{-}1\}$ evaluations under candidate prefix state $\widehat{C}_{m+1} = F_\theta(x_{\text{pre}}, y_{<m}, g_m)$ induced by an early discrete guess $g_m \in \mathcal{V}^B$, reaching continuous state $\widetilde{S}_{m+1}^{(u)}$. If block $m$ terminates with $y_m = g_m$, then $\widehat{C}_{m+1} = C_{m+1}$ and $\widetilde{S}_{m+1}^{(s)} = S_{m+1}^{(s)}$ for all $1 \le s \le u$; continuing from $\widetilde{S}_{m+1}^{(u)}$ for the remaining $R - u$ evaluations yields the exact serial output $y_{m+1}$.
\end{theorem}

\emph{Proof.} When $y_m = g_m$, \Cref{eq:discrete-prefix-kv} gives $\widehat{C}_{m+1} = F_\theta(x_{\text{pre}}, y_{<m}, y_m) = C_{m+1}$. Since initial state, global positional encodings, random draws $\xi_{m+1, s}$, and operators $\Phi_\theta^{(s)}$ match \Cref{eq:native-step} at every evaluation $s \le u$, induction yields $\widetilde{S}_{m+1}^{(u)} = S_{m+1}^{(u)}$, and running evaluations $u{+}1, \dots, R$ reproduces $y_{m+1}$. Across multi-hop chains under leak-free block-tree attention masking, indexing every active or Vault-cached node at block $k > m$ by its full uncommitted ancestor prefix $\mathbf{g}_{m:k-1} = (g_m, \dots, g_{k-1})$ preserves this invariant inductively: a node promotes to active root only after every block in $\mathbf{g}_{m:k-1}$ matches $(y_m, \dots, y_{k-1})$.\hfill$\square$

\textbf{Schedule invariance.} Because every promoted trajectory satisfies \Cref{thm:exact-inheritance} and mismatched branches are never committed, our pipeline is \emph{algorithmically lossless}: scheduling choices such as depth gating, mid-flight hot-swap, or Vault caching affect only wall-clock speed without altering the target sampling rule (numerical behavior in \Cref{sec:exp-main}).

\subsection{Multi-Hop Trajectory Pipelining and Mid-Flight Hot-Swap}
\label{sec:method-pipeline}

\begin{algorithm}[t]
\caption{CD-Spec: Cross-Block Self-Speculative Pipeline}
\label{alg:cdspec}
\small\raggedright
\begin{algorithmic}[1]
\STATE \textbf{Init:} $(\Phi_\theta, F_\theta)$, $(B,T,R)$, cost $c(\cdot)$, Vault $\mathcal{D}{\leftarrow}\emptyset$ ($K_{\mathrm{v}}{=}T$), $\mathrm{KV}_{\text{pre}}$, $m{\leftarrow}0$, $u_0{\leftarrow}0$, seed $\xi_0$, $d{\leftarrow}0$.
\WHILE{stopping criterion (EOS or token budget) not met}
    \STATE Run \textbf{one} static CUDA-Graph pass over blocks $(m,\dots,m{+}d)$ and pending clean-KV writes; for each $k$, set $u_k{\leftarrow}u_k{+}1$ and read $\hat{y}_k$ (\Cref{eq:native-step}).
    \IF{$u_m = R$ \COMMENT{Root finishes terminal evaluation}}
        \STATE Commit $y_m{\leftarrow}\hat{y}_m$ (stop if protocol termination met); purge $\mathcal{D}$ keys with $g_m \neq y_m$.
        \STATE \textbf{Verify or restore:} if live child ($d{\ge}1$) has $g_m{=}y_m$, append cached $\mathrm{KV}(y_m)$ to $\mathrm{KV}_{\text{pre}}$ and promote ($d{\leftarrow}d{-}1$); else discard live suffix, and restore $(y_m){\in}\mathcal{D}$ (with $d'{\ge}0$ $\mathcal{D}$ descendants, appending cached $\mathrm{KV}(y_m)$; $d{\leftarrow}d'$) or enqueue $\mathrm{KV}(y_m)$ write and start block $m{+}1$ at $u_{m+1}{=}0$ under $\xi_{m+1}$ ($d{\leftarrow}0$).
        \STATE Strip $y_m$ from remaining $\mathcal{D}$ keys; $m{\leftarrow}m{+}1$.
    \ENDIF
    \STATE \textbf{Cascade invalidation:} at shallowest $k{\in}\{m,\dots,m{+}d{-}1\}$ with $\hat{y}_k{\neq}g_k$, detach $j{\in}\{k{+}1,\dots,m{+}d\}$, store $u_j{\ge}1$ in $\mathcal{D}$ under key $\mathbf{g}_{m:j-1}$, and set $d{\leftarrow}k{-}m$.
    \IF{$\ell{=}m{+}d$ ran in Line~3 ($1{\le}u_\ell{<}R$)}
        \STATE Lookup $\mathbf{g}'_{m:\ell}{=}(\mathbf{g}_{m:\ell-1},\hat{y}_\ell)$ in $\mathcal{D}$ for cached $u^\star{\ge}1$ (else $u^\star{\leftarrow}0$).
        \STATE \textbf{If} \Cref{eq:cost-gate} (or root $u_m{=}R{-}1$ rule) holds: restore (with $\mathcal{D}$ descendants) or enqueue $\mathrm{KV}(\hat{y}_\ell)$ and start $\ell{+}1$ at $u_{\ell+1}{=}0$ under $\xi_{\ell+1}$ ($g_\ell{\leftarrow}\hat{y}_\ell$, update $d$).
    \ENDIF
\ENDWHILE
\end{algorithmic}
\end{algorithm}

\textbf{Cascaded multi-hop pipeline.} Speculating only one block ahead advances at most two blocks per pass, capping speedup below $2\times$ (and at $2R/(R{+}1)$ over an isolated two-block cycle). We instead advance an active cascade $(m, m{+}1, \dots, m{+}d)$ concurrently at each round (\Cref{alg:cdspec}, Figure~1b): block $m$ is the active root block at evaluation $u_m$, while each downstream block $m{+}i$ evolves at an earlier step $u_{m+i} < u_{m+i-1}$ conditioned on a discrete prefix guess $g_{m+i-1} \in \mathcal{V}^B$ emitted by its parent on an earlier round. Under the illustrative $R{=}4$ schedule of Figure~1a--b, one-round handoffs across \texttt{B0}--\texttt{B3} allow \texttt{B1} to promote with $3$ completed evaluations once \texttt{B0} verifies $y_0{=}g_0$ ($\checkmark$), committing four blocks in $7$ passes rather than $16$. Because uncommitted blocks do not yet have finalized clean KV, pending provisional clean-KV writes (\texttt{KV} arrows in Figure~1) are fused into the same static CUDA-Graph pass using a leak-free block-tree attention mask at exact global RoPE positions. In this mask, clean-KV write slots attend causally only to committed and ancestor clean KV, while each noisy block attends to its ancestor clean-KV chain and bidirectionally within its own $B$ tokens, adding no extra kernel launches even when a draft misses.

\begin{table*}[!t]
  \VenueTable{%
    Equal-weight four-task macro decode throughput ($\mathrm{tok/s}$), speedup ($\times$) over matched \textsc{Seq}, and macro score difference ($\Delta\text{Score}$, percentage points) across six CDLM configurations ($N{=}2{,}524$; paired prompt-bootstrap $95\%$ CIs in brackets).%
  }{tab:main-lossless}{%
    \footnotesize
    \setlength{\tabcolsep}{3.0pt}
    \begin{tabular*}{\textwidth}{@{\extracolsep{\fill}}l r rr cc@{}}
      \toprule
      Model $(B, T)$ & \textsc{Seq} ($\mathrm{tok/s}$) & \textsc{DtV} ($\mathrm{tok/s}$, $\times$) & \textsc{Nat.-DtRV} ($\mathrm{tok/s}$, $\times$) & \textbf{Ours} ($\mathrm{tok/s}$, $\times$) [$95\%$ CI] & $\Delta\text{Score}$ ($\mathrm{pp}$) [$95\%$ CI] \\
      \midrule
      Lafa-7B $(4, 4)$    & $39.2$  & $45.9$ $(1.17\times)$  & $54.4$ $(1.39\times)$  & $\mathbf{90.9}$ $(\mathbf{2.32\times})$ $[2.29,2.35]$  & $-0.53$ $[-1.89,+0.86]$ \\
      Lafa-7B $(4, 8)$    & $21.6$  & $30.1$ $(1.39\times)$  & $32.4$ $(1.50\times)$  & $\mathbf{68.9}$ $(\mathbf{3.19\times})$ $[3.14,3.23]$  & $+0.22$ $[-1.04,+1.52]$ \\
      Lafa-8B $(4, 32)$   & $4.9$   & $11.2$ $(2.30\times)$  & $11.0$ $(2.25\times)$  & $\mathbf{24.1}$ $(\mathbf{4.94\times})$ $[4.86,5.03]$  & $+0.18$ $[-0.92,+1.34]$ \\
      LLaCO-8B $(4, 8)$   & $19.4$  & $27.3$ $(1.41\times)$  & $29.1$ $(1.51\times)$  & $\mathbf{54.1}$ $(\mathbf{2.79\times})$ $[2.75,2.84]$  & $+0.26$ $[-1.59,+2.08]$ \\
      Sigma-8B $(32, 8)$  & $148.6$ & $144.7$ $(0.97\times)$ & $171.1$ $(1.15\times)$ & $\mathbf{222.7}$ $(\mathbf{1.50\times})$ $[1.49,1.51]$ & $-1.04$ $[-2.05,-0.02]$ \\
      Sigma-8B $(32, 16)$ & $78.5$  & $80.2$ $(1.02\times)$  & $94.0$ $(1.20\times)$  & $\mathbf{122.6}$ $(\mathbf{1.56\times})$ $[1.55,1.57]$ & $+0.93$ $[+0.02,+1.85]$ \\
      \bottomrule
    \end{tabular*}%
  }
\end{table*}

\textbf{Mid-flight hot-swap (Figure~1c, left).} Grouping block trajectories by how interim readouts evolve across steps (Figure~3a), step-$1$ stable blocks ($x{\to}x$) allow speculative cascades to run uninterrupted, whereas monotone mid-flight revisions ($x{\to}y$) cause static drafts to waste co-batched compute on outdated prefixes. After every pass, we scan the active chain top-down ($k = m, \dots, m{+}d{-}1$) and compare each parent's latest readout $\hat{y}_k$ against its child's assumed prefix $g_k$. At the shallowest mismatch $\hat{y}_k \neq g_k$, we detach the downstream suffix $(k{+}1, \dots, m{+}d)$ immediately so no descendant continues evolving on a stale prefix. In Figure~1c (left), when block $m$ updates its readout from $x$ to $y$ at round $2$, detaching the stale $x$-draft ($\times$) and redirecting block $m{+}1$ onto $\mathrm{KV}(y)$ at round $3$ lets block $m{+}1$ retain evaluations $1{\to}2$ on $y$ ($\checkmark$) upon verification.

\subsection{Dormant Trajectory Vault and Marginal-Cost Depth Gate}
\label{sec:method-stabilizers}

\textbf{Bounded dormant trajectory Vault (Figure~1c, right).} Under close token competition or stochastic re-noising, readouts often leave an earlier token sequence and later return ($x{\to}y{\to}x$ in Figure~3a; post-hit reversal rates in Figure~3b), causing hot-swap alone to discard valid downstream progress. For each node detached by cascade invalidation at block $j$ with $u_j \ge 1$ completed evaluations, we store $(u_j, \widetilde{S}_j^{(u_j)}, \hat{y}_j^{(u_j)}, \text{clean-KV entry})$ in a hash-indexed \textbf{Vault} $\mathcal{D}$ of capacity $K_{\mathrm{v}}{=}T$, keyed by its uncommitted ancestor prefix $\mathbf{g}_{m:j-1}$. Cached trajectories require no denoising computation while alternative prefixes execute, and resume directly from evaluation $u_j$, reusing their cached clean KV, if $\mathbf{g}_{m:j-1}$ reappears. Because each pass starts at most one new draft block (reaching $u_j \ge 1$ on the next pass) and each root commit after $R$ evaluations prunes unreachable branches, at most $R{-}2 \le T{-}1 < T$ reachable detached descendants can occupy $\mathcal{D}$ at any round; thus $K_{\mathrm{v}}{=}T$ retains every reachable detached node without overflow while keeping memory bounded for any sequence length.

\textbf{Hardware marginal-cost depth gate (Auto-Roofline; Figure~1d).} Speculating deeper along $(m, \dots, m{+}d)$ saves more steps when prefixes survive, but co-batching more blocks increases forward-pass latency. For the deepest active block $k = m{+}d$, we compute a negligible-cost heuristic prefix survival proxy $q_{\text{surv}} = \prod_{j=m}^{k}\tilde{p}_j(\hat{y}_j)$, where $\tilde{p}_j(\hat{y}_j) = \prod_{i=1}^{B}\big[\exp L_{j,i}(\hat{y}_{j,i}) / \sum_{v \in \mathrm{Top4}(L_{j,i})} \exp L_{j,i}(v)\big]$ normalizes top-$1$ scores over the top-$4$ candidate tokens at each position. As depth increases, $q_{\text{surv}}$ decays multiplicatively (\textbf{Gain}, teal bars in Figure~1d), while co-batching more blocks moves GPU execution from the memory-bandwidth-bound plateau toward compute saturation (\textbf{Cost}, amber curve in Figure~1d).

Using a one-time startup profile cached per GPU and configuration, we measure normalized multi-block step latency $c(M) = \tau_{\text{step}}(M)/\tau_{\text{step}}(1)$ across $M$ packed blocks in a forward pass (Figure~4b). For deepest active block $k$ ($1 \le u_k < R$) and candidate block $k{+}1$ with $u^\star \ge 0$ Vault-cached evaluations ($u^\star{=}0$ from step $0$; $u^\star{<}u_k$) and horizon $h{=}R{-}u_k$, Auto-Roofline admits hop $k{+}1$ whenever heuristic step benefit exceeds cumulative marginal cost:
\begin{equation}
  q_{\text{surv}} \cdot (u^\star + h) \;>\; \Delta c_{\text{init}}(u^\star) + (h - 1)\,\Delta c_{\text{step}},
  \label{eq:cost-gate}
\end{equation}
where $M{=}d{+}1$ counts active noisy blocks, $\Delta c_{\text{step}} = c(M{+}1) - c(M)$, $\Delta c_{\text{init}}(0) = c(M{+}2) - c(M)$ adds the fused clean-KV write block when starting from step $0$, and $\Delta c_{\text{init}}(u^\star\!>\!0) = \Delta c_{\text{step}}$ since Vault restorations reuse their cached clean KV. At $k{=}m, u_m{=}R{-}1$, hop $m{+}1$ is also admitted whenever $\Delta c_{\text{init}}(u^\star) < 1$, because co-batching its next evaluation with the root is cheaper than a standalone unit-cost pass after commit when the root readout holds. Under \Cref{eq:cost-gate}, narrow-block models with flat latency curves admit deep cascades, while wide-block models truncate deeper hops (such as $m{+}3$, $\times$ in Figure~1d) before co-batching latency rises sharply.

\section{Experiments}
\label{sec:experiments}

\begin{figure*}[!t]
  \centering
  \includegraphics[width=\textwidth]{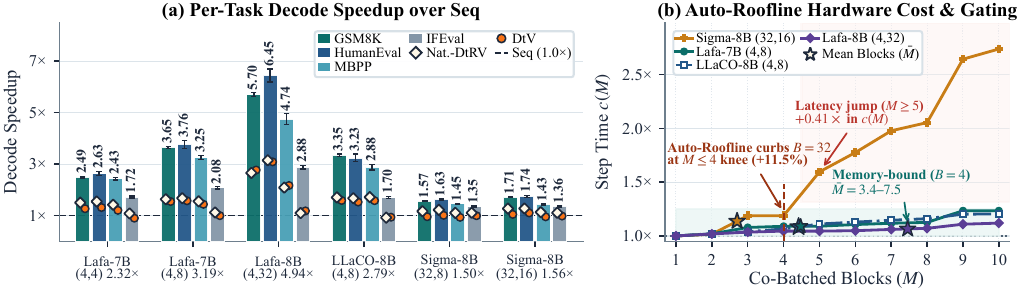}
  \caption{(a)~Per-task and macro decode speedups over \textsc{Seq} vs.\ \textsc{Nat.-DtRV} and \textsc{DtV} (paired prompt-bootstrap $95\%$ CIs). (b)~Normalized step latency $c(M)$ and mean co-batched blocks $\bar{M}$ ($\star$) under Auto-Roofline for four representative configurations.}
  \label{fig:decomp}
\end{figure*}

\subsection{Experimental Setup}
\label{sec:exp-setup}

\textbf{Models and benchmarks.} We evaluate six configurations across four open-weight CDLMs: Lafa-7B ($B{=}4, T{\in}\{4, 8\}$) and Lafa-8B ($B{=}4, T{=}32$), both with classifier-free guidance (CFG; \citealp{chavan2026largeflowlanguagemodels}), LLaCO-8B ($B{=}4, T{=}8$; \citealp{jia2026llacocontinuousdiffusionlarge}), and wide-block distilled Sigma-8B (Nemotron-Labs-Sigma-distill-8B-nfe8 and -nfe16, $B{=}32, T{\in}\{8, 16\}$; \citealp{yang2026largelanguagecontinuousdiffusion}). Evaluations cover GSM8K ($1{,}319$ prompts;~\citealp{cobbe2021trainingverifierssolvemath}), HumanEval ($164$;~\citealp{chen2021evaluatinglargelanguagemodels}), MBPP ($500$;~\citealp{austin2021programsynthesislargelanguage}), and IFEval ($541$, prompt-level strict accuracy; \citealp{zhou2023instructionfollowingevaluationlargelanguage}), totaling $2{,}524$ test prompts. Unless noted otherwise, all runs execute single-request decoding ($B_{\mathrm{req}}{=}1$) in $\mathrm{BF16}$ up to a $512$-token generation cap on an NVIDIA RTX~6000~Ada ($48\,\mathrm{GB}$) GPU. Following each model's official stopping rule under this $512$-token cap, we measure decode throughput ($\mathrm{tok/s}$) after matched prompt prefill until an EOS-containing block commits or $512$ tokens are reached on Lafa and LLaCO, and across all $16$ blocks ($512$ tokens, with post-hoc EOS truncation for scoring) on Sigma-8B, reporting equal-weight four-task macro averages (averaging per-task throughputs, speedups, and scores). Trajectory analyses (Figures~2--3) and schedule ablations (Table~3) use a stratified $256$-prompt subset ($64$ per benchmark), while static batching uses a stratified $64$-prompt subset ($16$ per benchmark) with a $256$-token cap.

\textbf{Matched backend and baselines.} \textsc{Seq}, our pipeline, and all baselines share the same static KV-cache, block-causal attention, and fused-commit CUDA-Graph backend (fusing each committed block's clean-KV write into the next block's first evaluation across all models, as in~\citealp{yang2026largelanguagecontinuousdiffusion}, so commit fusion gives zero speedup over \textsc{Seq}). Since no prior speculative decoder preserves exact cross-block CDLM trajectories (even Lafa's built-in self-speculation verifies drafts with an AR head, altering the target output rule), we adapt two-phase self-speculative decoding, where a cheaper pass of the target model drafts and a full pass verifies. Depending on whether self-drafting compresses the step schedule or truncates the native trajectory prefix, verification must either restart from step~$0$ or resume cached states. Coarse-step draft-then-verify ($\textsc{DtV}(T'^\star, \gamma^\star)$), following draft-and-reverify self-speculation~\citep{zhang-etal-2024-draft}, drafts $\gamma^\star$ blocks sequentially in Stage~1 with a $T'^\star\!<\!T$-step coarse schedule and re-verifies them alongside one bonus block ($\gamma^\star{+}1$ blocks) along native $T$-step trajectories from step~$0$ in Stage~2. Native partial-trajectory draft-then-resume-verify ($\textsc{Nat.-DtRV}(d^\star, \gamma^\star)$), following state-resuming self-speculation~\citep{elhoushi-etal-2024-layerskip, NEURIPS2025_3b01972c}, instead drafts each of $\gamma^\star$ blocks from its native evaluation-$d^\star$ readout ($d^\star\!<\!R$) and pauses its continuous state in Stage~1, then resumes all $\gamma^\star$ paused states alongside one bonus block in Stage~2. Both commit verified blocks up to and including the first mismatch, with $(T'^\star, \gamma^\star)$ and $(d^\star, \gamma^\star)$ tuned per model on the stratified $64$-prompt subset at a $512$-token cap, while our pipeline uses \Cref{eq:cost-gate} with $K_{\mathrm{v}}{=}T$ across all models. We also adapt three trajectory-modifying shortcuts onto the same backend under their default settings: \textsc{Adaptive Stop} (halting upon consecutive readout agreement with mean token entropy $<0.005$;~\citealp{vaina2024diffusionlanguagemodelsgeneration, shen2026blockaheadpromotingsampler}), \textsc{OBA} (two-block unverified state promotion;~\citealp{shen2026blockaheadpromotingsampler}), and \textsc{BatchStep} ($1$ warm-up evaluation followed by $s{=}2$ alternate-step prediction reuse; \citealp{NEURIPS2025_f588cca6}).

\begin{table*}[!t]
  \VenueTable{%
    Comparison with trajectory-modifying decoding shortcuts, reporting equal-weight macro decode speedups and downstream task scores ($\Delta\,\mathrm{pp}$ relative to matched \textsc{Seq}).%
  }{tab:lossy-vs-lossless}{%
    \footnotesize
    \setlength{\tabcolsep}{2.4pt}
    \begin{tabular*}{\textwidth}{@{\extracolsep{\fill}}ll r rr rr rr rr@{}}
      \toprule
      & & \textsc{Seq} & \multicolumn{2}{c}{\textsc{Adaptive Stop}} & \multicolumn{2}{c}{\textsc{OBA}} & \multicolumn{2}{c}{\textsc{BatchStep} ($s{=}2$)} & \multicolumn{2}{c}{\textbf{Ours} (Native Trajectory)} \\
      \cmidrule(lr){3-3} \cmidrule(lr){4-5} \cmidrule(lr){6-7} \cmidrule(lr){8-9} \cmidrule(l){10-11}
      Model & $(B, T)$ & Score ($\%$) & Spd. & Score ($\Delta\,\mathrm{pp}$) & Spd. & Score ($\Delta\,\mathrm{pp}$) & Spd. & Score ($\Delta\,\mathrm{pp}$) & Spd. & Score ($\Delta\,\mathrm{pp}$) \\
      \midrule
      Lafa-7B  & $(4, 4)$   & $66.48$ & $1.25\times$ & $66.52$ $(+0.05)$ & $1.87\times$ & $54.86$ $(-11.62)$ & $1.62\times$ & $58.54$ $(-7.94)$ & $\mathbf{2.32\times}$ & $65.94$ $(-0.53)$ \\
      Lafa-7B  & $(4, 8)$   & $68.41$ & $1.51\times$ & $68.43$ $(+0.02)$ & $1.89\times$ & $62.30$ $(-6.11)$  & $1.74\times$ & $65.98$ $(-2.44)$ & $\mathbf{3.19\times}$ & $68.64$ $(+0.22)$ \\
      Lafa-8B  & $(4, 32)$  & $69.34$ & $1.99\times$ & $70.46$ $(+1.12)$ & $1.92\times$ & $67.93$ $(-1.41)$  & $1.89\times$ & $69.82$ $(+0.48)$ & $\mathbf{4.94\times}$ & $69.52$ $(+0.18)$ \\
      LLaCO-8B & $(4, 8)$   & $57.39$ & $1.30\times$ & $57.43$ $(+0.04)$ & $1.95\times$ & $41.39$ $(-16.00)$ & $1.59\times$ & $56.16$ $(-1.23)$ & $\mathbf{2.79\times}$ & $57.65$ $(+0.26)$ \\
      Sigma-8B & $(32, 8)$  & $49.03$ & $1.43\times$ & $48.55$ $(-0.48)$ & $\mathbf{1.89\times}$ & $49.59$ $(+0.56)$ & $1.77\times$ & $44.41$ $(-4.62)$ & $1.50\times$ & $47.99$ $(-1.04)$ \\
      Sigma-8B & $(32, 16)$ & $49.82$ & $1.54\times$ & $49.77$ $(-0.06)$ & $\mathbf{1.92\times}$ & $49.25$ $(-0.57)$ & $1.85\times$ & $50.06$ $(+0.23)$ & $1.56\times$ & $50.76$ $(+0.93)$ \\
      \bottomrule
    \end{tabular*}%
  }
\end{table*}
\subsection{Main Acceleration Results and Algorithmic Losslessness}
\label{sec:exp-main}

\textbf{Algorithmically lossless speedups.} Our pipeline accelerates every configuration without retraining (Table~1) and outperforms both \textsc{DtV} and \textsc{Nat.-DtRV} on all $24$ configuration--benchmark pairs, running $1.22\times$ to $2.44\times$ faster than the stronger two-stage baseline on each (Figure~4a). Macro speedup reaches $2.32\times$--$4.94\times$ on narrow-block ($B{=}4$) models, raising $32$-step Lafa-8B from $4.9$ to $24.1\,\mathrm{tok/s}$ and peaking at $6.45\times$ on HumanEval and $5.70\times$ on GSM8K. On wide-block Sigma-8B ($B{=}32$), macro speedup reaches $1.50\times$--$1.56\times$, while coarse few-step whole-block inaccuracy leaves even the best tuned \textsc{DtV} configuration at $0.97\times$--$1.02\times$. Even on open-ended IFEval prompts, where static \textsc{Nat.-DtRV} and \textsc{DtV} remain near serial speed ($0.90\times$--$1.18\times$ on $B{=}4$ models), our pipeline achieves $1.70\times$--$2.88\times$ via mid-flight hot-swap.

\textbf{Algorithmic losslessness and numerical behavior.} Our pipeline is \emph{algorithmically lossless} in that it executes the exact native sampling rule without step or state approximation (\Cref{thm:exact-inheritance}), matching $100\%$ of serial tokens in $\mathrm{FP32}$ across all six configurations on a $100$-prompt verification subset at a $128$-token cap. In $\mathrm{BF16}$, however, floating-point addition is non-associative: packing a varying number of blocks into one forward pass changes GPU matrix-multiply and attention reduction orders, producing tiny rounding differences that can occasionally flip near-tie argmax tokens over multi-step trajectories (just as batching alters outputs in standard $\mathrm{BF16}$ LLM inference). Indeed, merely padding non-speculative serial decoding with dummy rows induces comparable $\mathrm{BF16}$ drift, whereas holding matrix batch width and attention tiling fixed between \textsc{Seq} and our pipeline restores $64/64$ ($32{,}768/32{,}768$-token) bit-identical $\mathrm{BF16}$ outputs even on wide-block Sigma-8B ($T \in \{8, 16\}$), where $32$-token blocks are most sensitive to rounding. Under standard dynamic $\mathrm{BF16}$ co-batching across all $2{,}524$ prompts, four-task macro scores remain within $[-1.04, +0.93]\,\mathrm{pp}$ of \textsc{Seq} (Table~1).

\begin{table*}[!t]
  \VenueTable{%
    Cumulative component ablation~(a) and interleaved single-factor throughput comparisons~(b) across all six configurations on the $256$-prompt stratified subset (speedups thus differ slightly from full-set Table~1; \Cref{sec:exp-ablation}).%
  }{tab:ablation-ladder}{%
    \footnotesize
    \setlength{\tabcolsep}{3.0pt}
    \begin{tabular*}{\textwidth}{@{\extracolsep{\fill}}l rrrrrr@{}}
      \toprule
      & \multicolumn{2}{c}{Lafa-7B} & Lafa-8B & LLaCO-8B & \multicolumn{2}{c}{Sigma-8B} \\
      \cmidrule(lr){2-3} \cmidrule(lr){4-4} \cmidrule(lr){5-5} \cmidrule(l){6-7}
      Configuration / Controlled Comparison & $(4,4)$ & $(4,8)$ & $(4,32)$ & $(4,8)$ & $(32,8)$ & $(32,16)$ \\
      \midrule
      \multicolumn{7}{@{}l@{}}{\textbf{(a) Cumulative ablation:} Macro speedup over serial decoding ($\times$)} \\
      $0$\quad Serial (\textsc{Seq})                                & $1.00$ & $1.00$ & $1.00$ & $1.00$ & $1.00$ & $1.00$ \\
      $1$\quad One-hop (no Hot-Swap, Auto-Roofline, or Vault)       & $1.42$ & $1.39$ & $1.44$ & $1.42$ & $1.04$ & $1.03$ \\
      $2$\quad $+$ Multi-hop (uncorrected)                          & $1.75$ & $1.71$ & $1.43$ & $1.63$ & $0.67$ & $0.51$ \\
      $3$\quad $+$ Hot-Swap                                         & $2.28$ & $3.09$ & $4.49$ & $2.60$ & $1.35$ & $1.27$ \\
      $4$\quad $+$ Auto-Roofline                                    & $2.26$ & $3.12$ & $4.54$ & $2.64$ & $1.48$ & $1.45$ \\
      $5$\quad $+$ Vault ($K_{\mathrm{v}}{=}T$, \textbf{Full})      & $\mathbf{2.29}$ & $\mathbf{3.13}$ & $\mathbf{4.80}$ & $\mathbf{2.71}$ & $\mathbf{1.52}$ & $\mathbf{1.55}$ \\
      \midrule
      \multicolumn{7}{@{}l@{}}{\textbf{(b) Matched ablations:} Paired relative throughput change ($\%$)} \\
      \quad Multi-hop vs.\ one-hop, Hot-Swap only                   & $+40.4$ & $+77.7$ & $+151.0$ & $+52.1$ & $+1.2$ & $-4.0$ \\
      \quad Multi-hop vs.\ one-hop, all mechanisms                  & $+41.4$ & $+79.2$ & $+167.2$ & $+54.9$ & $+8.5$ & $+9.4$ \\
      \quad Full vs.\ Full w/o Auto-Roofline                        & $+0.4$  & $+0.1$  & $+2.2$   & $+0.4$  & $+9.1$ & $+11.5$ \\
      \quad Full vs.\ Full w/o Vault                                & $+1.6$  & $+0.1$  & $+5.7$   & $+1.5$  & $+2.8$ & $+6.9$ \\
      \bottomrule
    \end{tabular*}%
  }
\end{table*}
\subsection{Comparison with Trajectory-Modifying Shortcuts}
\label{sec:exp-lossy}

Heuristics that modify the native $T$-step trajectory forfeit per-sample equivalence (Table~2). On wide-block Sigma-8B, \textsc{OBA} attains higher raw speedups ($1.89\times$ to $1.92\times$) at similar macro scores, though without per-sample trajectory equivalence (while \textsc{BatchStep} drops $4.62\,\mathrm{pp}$ on $8$-step Sigma-8B). On narrow-block ($B{=}4$) models, however, \textsc{OBA} drops macro score by $16.00\,\mathrm{pp}$ on LLaCO-8B and $11.62\,\mathrm{pp}$ on $4$-step Lafa-7B ($7.94\,\mathrm{pp}$ for \textsc{BatchStep}). \textsc{Adaptive Stop} preserves task scores, but limits speedup to $1.25\times$--$1.99\times$, well below our algorithmically lossless $2.32\times$--$4.94\times$ on $B{=}4$ models.

\subsection{Ablation Studies and System Generalization}
\label{sec:exp-ablation}

\textbf{Multi-hop depth ablation.} On the $256$-prompt stratified subset (Table~3b reports paired relative change $100[\frac{1}{4}\sum_t (v_{A,t}/v_{B,t}) - 1]$ from interleaved runs over task-$t$ decode throughputs $v_{A,t}$ and $v_{B,t}$), extending speculation beyond a matched one-hop control (with hot-swap, Auto-Roofline, and the Vault all active) increases throughput by ${+}41.4\%$ to ${+}167.2\%$ on $B{=}4$ models and by ${+}8.5\%$ and ${+}9.4\%$ on $B{=}32$ Sigma-8B. Substantial wide-block multi-hop gains require our stabilizers: with hot-swap alone, extending beyond one hop changes Sigma-8B throughput by only ${+}1.2\%$ at $T{=}8$ and ${-}4.0\%$ at $T{=}16$, whereas enabling Auto-Roofline and the Vault yields ${+}8.5\%$ and ${+}9.4\%$. Along the cumulative ladder (Table~3a), uncorrected multi-hop chaining slows Sigma-8B $(32,16)$ to $0.51\times$ (Row~2) because co-batching stale downstream blocks inflates mean pass latency from $24.03$ to $52.60\,\mathrm{ms}$ despite slightly fewer passes per $1{,}000$ tokens ($531.2{\to}473.8$). Adding hot-swap (Row~3) cuts both pass count ($310.0$) and pass latency ($32.79\,\mathrm{ms}$), reaching $1.27\times$ on Sigma-8B $(32,16)$ and $2.28\times$--$4.49\times$ on $B{=}4$.

\textbf{Contributions of Auto-Roofline and Vault.} Together, Auto-Roofline and the Vault add ${+}22.3\%$ paired throughput over hot-swap-only multi-hop pipelining on Sigma-8B $(32,16)$. In the single-factor contrasts of Table~3b, Auto-Roofline curbs $B{=}32$ co-batching near the $M{\le}4$ knee before normalized step latency $c(M)$ jumps by ${+}0.41\times$ at $M{=}5$ (Figure~4b), adding ${+}9.1\%$ and ${+}11.5\%$ over Full without Auto-Roofline ($\bar{M}\in[2.5,2.7]$). On the flatter cost curves of $B{=}4$ models, enabling Auto-Roofline changes throughput by at most $2.2\%$ ($\bar{M}\in[3.4,7.5]$). Enabling the Vault ($K_{\mathrm{v}}{=}T$) adds ${+}5.7\%$ on Lafa-8B and ${+}6.9\%$ on Sigma-8B $(32,16)$ within $\le 80\,\mathrm{MiB}$ of Vault memory ($<0.5\%$ of model weights).

\textbf{Generalization.} After re-profiling $c(M)$ once at startup on an NVIDIA RTX~5090 Blackwell GPU, the same pipeline with unchanged settings accelerates every configuration and benchmark on the full test sets, reaching $1.43\times$ to $4.29\times$ macro speedup. On $80$ IFEval prompts evaluated under $256$-, $512$-, and $1{,}024$-token caps, speedups also grow monotonically across all six configurations (from $1.12\times$--$2.89\times$ at $256$ tokens to $1.50\times$--$3.03\times$ at $1{,}024$ tokens). Under static batching ($B_{\mathrm{req}}\in\{1,2,4,8\}$ on the $64$-prompt subset at a $256$-token cap), gating total co-batched blocks across active requests retains $1.15\times$--$1.49\times$ speedups at batch size $8$ on all $B{=}4$ models (up to $166.1\,\mathrm{tok/s}$, vs.\ $0.88\times$--$1.02\times$ without gating). On $B{=}32$ Sigma-8B, once batch sizes $4$--$8$ saturate Tensor Cores, Auto-Roofline matches batched serial throughput ($0.98\times$--$1.00\times$, up to $397.5\,\mathrm{tok/s}$) and avoids slowing down to $0.38\times$--$0.49\times$ under ungated speculation.

\section{Conclusion}
\label{sec:conclusion}

We showed that in block-causal CDLMs, discrete whole-block readouts often match final outputs well before the $T$-step trajectory finishes, even as continuous states keep evolving. Exploiting discrete-prefix conditioning, our training-free, algorithmically lossless self-speculative pipeline, CD-Spec, advances the active block and a multi-hop cascade of future blocks along native trajectories in one packed forward pass. Mid-flight hot-swap, a bounded trajectory Vault, and Auto-Roofline marginal-cost gating keep multi-hop speculation effective across readout revisions, temporary reversals, and wide-block GPU compute limits, delivering $1.50\times$--$4.94\times$ macro decode speedups across six CDLM configurations. Overall, these results show that early discrete readout stabilization unlocks substantial cross-block parallelism without altering native continuous sampling.

\bibliographystyle{icml2027}
\bibliography{references}

\end{document}